\documentclass[11pt]{article}

\usepackage[final]{acl}
\usepackage{times}
\usepackage{latexsym}
\usepackage[T1]{fontenc}
\usepackage[utf8]{inputenc}
\usepackage{microtype}
\usepackage{inconsolata}
\usepackage{graphicx}
\usepackage{overpic}
\usepackage{booktabs}
\usepackage{tabularx}
\usepackage{placeins}
\usepackage{stfloats}
\title{SynPath-MAS: Multi-Agent Generation of Patient-Specific Clinical Pathways After Emergency Department Admission}
\author{
\textbf{Jingyao Cai\textsuperscript{1}, Bao Huarui\textsuperscript{2}, William Poulett\textsuperscript{3},} \\
\textbf{Jonathan Pearson\textsuperscript{4}, Xiaowan Li\textsuperscript{5}, Xiaosong Yang\textsuperscript{1}} \\
{\normalfont \textsuperscript{1}Bournemouth University, Bournemouth, UK} \\
{\normalfont \textsuperscript{2}The First Affiliated Hospital of USTC, Hefei, China} \\
{\normalfont \textsuperscript{3}NHS England, UK\quad \textsuperscript{4}National Health Service, UK} \\
{\normalfont \textsuperscript{5}Hiroshima University, Hiroshima, Japan} \\
{\normalfont\texttt{\{jcai, xyang\}@bournemouth.ac.uk, baohuarui0927@163.com}} \\
{\normalfont\texttt{\{william.poulett1, jonathanpearson\}@nhs.net, d233196@hiroshima-u.ac.jp}}
}

\begin{document}
\maketitle

\begin{abstract}

Care after emergency department (ED) assessment can involve multiple clinical services, interdependent activities and alternative management routes.
Generating structured pathways could support the exploration of complex care scenarios and provide synthetic examples of possible care processes.
We present the SynPath multi-agent system (SynPath-MAS), which generates patient-specific clinical pathways from information available after ED assessment.
A registry based on the National Health Service (NHS) Treatment Function Code (TFC) framework links clinical needs to relevant services.
Clinical Agents generate specialist activities that undergo multidisciplinary review, revision and integration.
The pathways specify service responsibilities, clinical dependencies, sequential and parallel activities, and alternative or contingency routes supported by the case.
Clinician and large language model (LLM) evaluations indicated favourable overall pathway quality on clinician-reviewed synthetic ED cases.
These findings support the feasibility of structured pathway generation within the evaluated setting.
The framework could support clinical scenario exploration, while its outputs could provide synthetic pathway data for demonstrating and comparing care options.
With further validation and adaptation for patients, these outputs may also support clearer communication about anticipated care.
\end{abstract}

\section{Introduction}
\label{sec:introduction}

EDs in England face sustained demand and long waits.
NHS England recorded 7.27 million accident and emergency (A\&E) attendances in June--August 2026, with 5.46 million patients treated, admitted or discharged within four hours \citep{nhsEngland2026Summer}.
In 2025--26, only 60.9\% of attendances at major Type~1 departments met the four-hour standard \citep{nao2026Flow}.
Care after initial ED assessment can involve multiple services, interdependent activities and alternative management routes.
A patient-specific pathway must specify the proposed activities, responsible services, clinical dependencies and conditions for switching between routes.
The challenge is to organise these activities into a coherent pathway while preserving clinically relevant alternatives and uncertainty.

Clinical artificial intelligence (AI) has been studied for ED triage, diagnosis and specialist referral \citep{gaber2025workflows}, as well as treatment decisions \citep{hager2024clinical} and patient-specific treatment planning \citep{hsu2025medplan}.
The Multi-Agent Inpatient Pathways (MAP) framework \citep{chen2026map} extends this work through agents for inpatient triage, diagnosis and treatment selection.
Patient-journey research examines tasks across stages of care \citep{wu2024medjourney}, while pathway-discovery studies analyse care processes in existing records \citep{muyama2024discovery}.
We focus on a complementary generation task: constructing prospective post-ED pathways with explicit activities, service responsibilities, dependencies and conditions for alternative care routes.
Such pathways could allow researchers to inspect how proposed care differs across routes and clinical scenarios.

We introduce SynPath-MAS, a multi-agent framework that generates patient-specific clinical pathways from information available after ED assessment.
A registry based on the NHS TFC framework \citep{nhsDigital2025TFC} links clinical needs to relevant services.
Clinical Agents generate specialist activities, conduct multidisciplinary team (MDT) review across services and revise their contributions.
An independent agent integrates these activities and specifies their clinical order, dependencies and possible parallel progression.
The output specifies a leading route and may include alternative or contingency routes supported by the case, with conditions for their use.

As a research tool, SynPath-MAS could be used to explore how proposed care changes across different clinical inputs.
Combined with case-generation methods, it could support targeted studies of edge cases, such as uncommon presentations or complex combinations of care needs.
Its outputs could provide synthetic pathway data for clinical demonstrations and comparison of activities, service involvement and conditions for changing care.
Studies in the United Kingdom (UK) describe patients' uncertainty when information about the care process is limited and report anxiety associated with unclear next steps \citep{craston2025patient,ablard2020ideal}.
With clinical review and adaptation for patient use, the pathways may also help explain anticipated care and the circumstances under which plans could change.

We make three contributions to the generation of patient-specific clinical pathways.
First, we introduce an NHS TFC-based registry that links care needs to clinical services and Clinical Agents with defined professional scopes.
Second, we develop a multi-agent workflow that generates, reviews, revises and integrates service-specific activities into pathways with clinical dependencies and conditional routes.
Third, we assess pathway quality through clinician review and two independent LLM judges.
Evaluation includes baseline comparisons, component ablations and tests across generation models.

\section{Related Work}
\label{sec:related}

\subsection{Clinical Decision-Making in Hospital Care}

Evaluations of LLMs have examined information gathering, diagnosis and treatment decisions, highlighting the need to assess guideline adherence alongside diagnostic accuracy \citep{hager2024clinical}. In emergency care, LLM workflows have been evaluated on triage acuity, specialty referral and diagnosis using ED records \citep{gaber2025workflows}.

Treatment-planning research extends this work to patient-specific plans and collaboration. MedPlan \citep{hsu2025medplan} separates clinical assessment from treatment planning, while MAP \citep{chen2026map} coordinates agents for inpatient triage, diagnosis and treatment. AI Hospital \citep{fan2025aihospital} simulates interactions among Doctor, Patient and Examiner agents to evaluate symptom collection, examination recommendations, diagnosis and treatment. These systems support patient-specific treatment planning, collaborative reasoning and interactive evaluation. SynPath-MAS generates structured post-ED pathways that link patient-specific activities to responsible services, clinical dependencies and conditions for alternative care routes.

\subsection{Patient Journey and Pathway Modelling}

Patient-journey research often reconstructs care processes from recorded clinical events. A systematic review identified clustering and process mining as common approaches to pathway discovery \citep{muyama2024discovery}. In emergency care, process mining and stochastic modelling have been used to analyse patient flows, length of stay and admission or discharge probabilities \citep{rismanchian2023journeys}.

Simulated journeys also provide a basis for generating synthetic clinical documentation. \citet{poulett2026syntheticnotes} combine Synthea UK patient generation with LLM-generated admissions and journeys, then generate clinical notes from the simulated events. Their pipeline includes validation and augmentation to improve consistency and documentation diversity. The synthetic input cases in this study were generated with the NHS Clinical Notes toolkit. SynPath-MAS generates the proposed post-ED pathways from the clinical information in those cases.

Other work uses longitudinal patient records to forecast future clinical events. Foresight \citep{kraljevic2024foresight} predicts biomedical concepts, including disorders and procedures, from electronic health records. NOAH \citep{susetzky2026noah} uses a time-aware generative transformer to represent and forecast multimodal patient trajectories. MedJourney \citep{wu2024medjourney} evaluates tasks across planning, access, care delivery and ongoing care. SynPath-MAS shares NOAH's interest in anticipating care, but generates proposed clinical activities after ED assessment. Its pathways specify service responsibilities, alternative care routes and activity dependencies.

\section{Methodology}
\label{sec:method}

SynPath-MAS generates a patient-specific clinical activity plan from information available after ED assessment.
Let $x$ denote the input case, including patient information, clinical history, examination and investigation findings, and preliminary diagnoses.
Let $p=\mathrm{Normalise}(x)$ denote the patient representation used for pathway generation.
Given the clinical service and agent registry $\mathcal{R}$, the overall mapping is
\begin{equation}
\mathcal{Y}=\mbox{SynPath-MAS}(p;\mathcal{R}).
\label{eq:synpath-overall}
\end{equation}

\begin{figure*}[t]
  \centering
  \includegraphics[width=\textwidth]{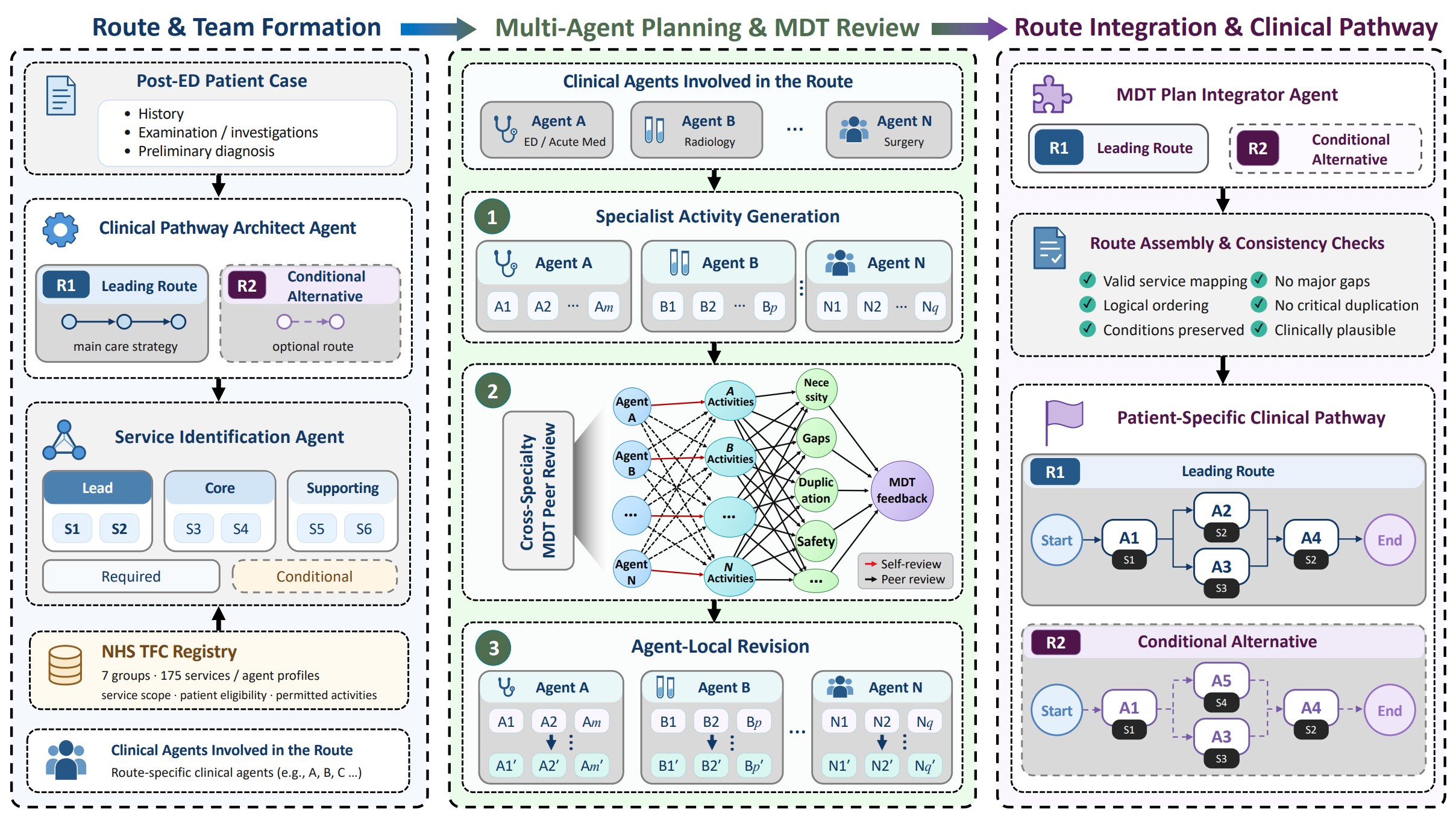}
  \caption{
Overview of SynPath-MAS.
Route and service selection is followed by specialist activity generation, MDT review and revision, and route integration.
Outputs specify sequential, parallel and conditional clinical activities.
Acute Med denotes acute medicine.
}
  \label{fig:clinical-architecture}
\end{figure*}

The output $\mathcal{Y}$ contains clinical activities for each route, their corresponding services, activation conditions and clinical dependencies.
Figure~\ref{fig:clinical-architecture} illustrates the three main stages of pathway generation.
The Clinical Pathway Architect Agent defines care routes from the patient's current clinical information.
The Service Identification Agent identifies the hospital services needed for each route.
Clinical Agents generate specialist activities, conduct MDT peer review, and revise their own activities.
An independent MDT Plan Integrator Agent combines the revised activities and organises their clinical order and possible parallel progression.

\subsection{NHS TFC Service Registry}
\label{sec:method-registry}

The clinical service and agent registry $\mathcal{R}$ associates each service in the NHS TFC framework with a Clinical Agent profile.
It contains seven service groups, 175 clinical service entries and 175 corresponding agent profiles.
Each service entry specifies its code, description, service group and eligible patient population.
The corresponding Clinical Agent profile defines the service's clinical expertise, permitted activity types and professional constraints.
This mapping establishes the clinical scope of each Clinical Agent and the services available for pathway generation.
Service identification considers only entries whose population criteria match the patient.

\subsection{Clinical Pathway Architect Agent}
\label{sec:method-formation}

The Clinical Pathway Architect Agent defines clinically plausible care routes from the patient's current clinical information.
Its output is a pathway frame containing a description of each route,
\begin{equation}
\mathcal{F}=\mathrm{Architect}(p)=\{f_r\}_{r\in\mathcal{K}}.
\label{eq:pathway-frame}
\end{equation}

The index set $\mathcal{K}$ identifies the routes generated from the available patient information.
Each $f_r$ specifies a clinical strategy, ordered major steps, care needs and an expected endpoint.
Each care need is associated with a route step and states the supporting patient information and the clinical capability required.
These care needs guide the identification of clinical services and subsequent activity generation.

The agent generates one leading route and may add alternatives or contingencies supported by the patient's current information.
It specifies an activation condition for each alternative or contingency route.
These routes represent clinically plausible care options and do not exhaust all possible trajectories.
The Architect defines the clinical capabilities needed along each route, leaving service identification and detailed activity generation to the corresponding agents.

\subsection{Service Identification Agent}
\label{sec:method-mdt}

For each route $f_r$, the Service Identification Agent identifies hospital services needed for its clinical strategy and care needs.
It uses patient information and registry descriptions to identify relevant service groups and then services within those groups.
It assigns each service a lead, core or supporting role and specifies its clinical tasks, priority and required or conditional involvement.
The resulting service assignments for route $r$ are represented by
\begin{equation}
\mathcal{S}_r=\mathrm{Identify}(p,f_r;\mathcal{R}).
\label{eq:service-identification}
\end{equation}

Each service code identifies the corresponding Clinical Agent profile, defining the MDT for the patient case.
The team comprises the Clinical Agents corresponding to services identified across the routes,
\begin{equation}
\mathcal{T}=\mathrm{Team}(\{\mathcal{S}_r\}_{r\in\mathcal{K}};\mathcal{R}).
\label{eq:team-derivation}
\end{equation}

The subset $\mathcal{T}_r\subseteq\mathcal{T}$ contains the Clinical Agents contributing to route $r$.
A Clinical Agent may contribute to multiple routes, with its clinical tasks specified separately for each route.

\subsection{Clinical Service Agents}

Each Clinical Agent generates, reviews and revises clinical activities within the scope of its corresponding service.
These activities are developed through specialist generation, MDT peer review and revision for each route.

\subsubsection{Specialist Activity Generation}
\label{sec:method-generation}

Each Clinical Agent generates the activities that its corresponding service contributes to a given route.
For agent $a\in\mathcal{T}_r$, the input includes patient information $p$, route description $f_r$, its service assignment and its Clinical Agent profile.
Information about the other services and Clinical Agent profiles on the same route provides context for coordinating clinical contributions.
The activities generated by agent $a$ for route $r$ are
\begin{equation}
\mathcal{D}_{r,a}=\mathrm{Generate}_a(p,f_r,\mathcal{S}_r;\mathcal{R}).
\label{eq:specialist-generation}
\end{equation}

Each activity specifies a clinical action, its patient-specific rationale, clinical timing, activation condition, and completion and safety criteria.
Activities are associated with the relevant route step and with care needs where applicable.
Together, these activities describe the clinical work that the service contributes to the patient's pathway.

\subsubsection{MDT Peer Review}
\label{sec:method-review}

MDT peer review examines the clinical appropriateness and coordination of the services and activities on each route.
For route $r$, $\mathcal{H}_r$ denotes the patient information, route description, service assignments and activities $\mathcal{D}_r=\{\mathcal{D}_{r,a}:a\in\mathcal{T}_r\}$ considered during review.
Each Clinical Agent in $\mathcal{T}_r$ reviews these services and activities from its professional perspective.
This includes its own activities and those generated by the other Clinical Agents on the route.

Each review assesses clinical necessity, appropriateness, service allocation and compatibility, and identifies missing work, duplication or safety concerns.
Prerequisites and activation conditions are considered when they affect the clinical appropriateness or safety of an activity.
Each agent produces a structured review report containing assessments of services and activities, recommended changes, and identified gaps in clinical work.
The structured review reports for route $r$ form the collection
\begin{equation}
\mathcal{Q}_r=\{\mathrm{Review}_a(\mathcal{H}_r):a\in\mathcal{T}_r\}.
\label{eq:mdt-review}
\end{equation}

Here, $\mathcal{H}_r$ is the information being reviewed, and $\mathrm{Review}_a(\mathcal{H}_r)$ is the report produced by agent $a$.

\subsubsection{Route Revision}
\label{sec:method-revision}

Each Clinical Agent updates its own service's activities in response to MDT review findings.
For agent $a$ on route $r$, the revised activity set is
\begin{equation}
\mathcal{D}'_{r,a}=\mathrm{Revise}_a(\mathcal{H}_r,\mathcal{Q}_r).
\label{eq:route-revision}
\end{equation}

The revision uses patient and route information, agent $a$'s activities, and review findings concerning its service, activities and assigned gaps.
The agent adds, modifies or removes activities when the review identifies a clinically justified change within its professional scope.
Activities that require no change remain part of the route's activity set.
After revision, $\mathcal{T}'_r$ denotes the Clinical Agents whose services remain involved in route $r$.

\subsection{MDT Integration, Activity Ordering and Safety Checks}
\label{sec:method-integration}

For each route, an independent MDT Plan Integrator Agent combines the activities produced by the Clinical Agents after revision.
It considers the patient information, route description, service assignments and revised activities $\mathcal{D}'_r=\{\mathcal{D}'_{r,a}:a\in\mathcal{T}'_r\}$.
The integrated plan produced for route $r$ is represented by
\begin{equation}
\mathcal{I}_r=\mathrm{Integrate}(p,f_r,\mathcal{D}'_r).
\label{eq:route-integration}
\end{equation}

The integrator retains activities with distinct clinical purposes and consolidates only clinically equivalent duplicates.
Each final activity remains associated with its service, Clinical Agent, route step and activation condition.
This preserves the clinical contributions of the different services while removing duplication.

The integrator arranges activities into ordered clinical stages, with one or more lanes in each stage.
A lane contains activities that proceed sequentially, while compatible lanes within the same stage may proceed in parallel.
A later stage follows completion of the preceding lanes whose activation conditions apply.
The resulting order specifies which activities must precede others, which may occur concurrently, and which depend on an activity's activation condition.

Each integrated route is checked for activity coverage, preservation of care need mappings and service assignments, and consistency of dependencies and activation conditions.
Every revised activity must be represented once, either individually or within a group of clinically equivalent activities.
The route plans form the patient's complete clinical activity plan in the order defined by the Architect,
\begin{equation}
\mathcal{P}=\mathrm{Assemble}(\{\mathcal{I}_r\}_{r\in\mathcal{K}}).
\label{eq:plan-assembly}
\end{equation}

Across the assembled plan, consistency checks confirm that activities remain assigned to their routes and that activity coverage and activation conditions are preserved.
The final output $\mathcal{Y}$ specifies clinical activities by route, corresponding services and Clinical Agents, sequential and parallel relationships, and conditions for clinical progression.

\section{Experiment Setup}
\label{sec:setup}

\subsection{Dataset}
\label{sec:setup-dataset}
We used 93 synthetic ED cases generated with the NHS Clinical Notes toolkit \citep{poulett2026syntheticnotes} and reviewed by clinicians for clinical plausibility.
Each case included ED findings, relevant information from the patient's medical record and an initial diagnosis; cases covered common and less frequent clinical conditions.

\subsection{Evaluation Criteria}
\label{sec:setup-rubric}
Pathways were assessed on seven criteria using a five-point Likert scale (1--5), with higher scores indicating better quality.
The criteria were Patient-Specific Pathway Appropriateness (PSPA), Clinical Pathway Completeness (CPC), Multidisciplinary Team Coordination (MTC), and Temporal Dependency Coherence (TDC).
The remaining criteria were Contingency Planning Quality (CPQ), Pathway Clinical Safety (PCS), and Overall Pathway Quality (OPQ).
Full definitions are provided in Appendix~\ref{app:criteria}.

\subsection{Evaluation Protocol}
\label{sec:setup-evaluation}
\paragraph{Clinician expert evaluation.}
Eight clinicians assessed SynPath-MAS pathways for 93 cases using the corresponding clinical notes and seven criteria, with at least two independent reviews per case.
Each clinician rated 38 cases, yielding 304 reviews.
For blinded pairwise comparisons, each clinician selected a preferred pathway or a tie for five pairs per baseline, totalling 45 judgments per clinician.
Each of the nine baseline comparisons received 40 judgments, giving 360 overall; additional allocation details are provided in Appendix~\ref{app:clinicians}.

\paragraph{LLM-as-Judge evaluation.}
GPT-6.1 Sol \citep{openai2026gpt61sol} and Claude Opus 5.5 \citep{anthropic2026opus55} independently scored pathways using an LLM-as-a-judge protocol \citep{zheng2023judging} and the same clinical notes and criteria.
Each judge evaluated SynPath-MAS, all baselines, the ablation variants and alternative generation backbones; their ratings were analysed separately.

\paragraph{Statistical analysis.}
\label{sec:setup-statistics}
Clinician summaries used case-level averages across reviewers; LLM summaries used individual case scores.
For clinician, SynPath-MAS LLM and backbone ratings, we report means, sample standard deviations (SDs) and two-sided 95\% $t$-based confidence intervals (CIs).
Positive ratings were individual clinician scores of 4 or 5, with percentages calculated over all 304 ratings per criterion.
OPQ was independently rated; Total was the mean of all seven scores within each case, averaged across cases.
For preference comparisons, $W$, $L$ and $T$ denoted SynPath-MAS wins, losses and ties; win rate was $W/(W+L)$, excluding ties.

Baseline and ablation scores were compared with SynPath-MAS using two-sided paired $t$ tests on matched cases.
Holm correction covered nine baseline or five ablation comparisons, separately for each judge and metric (Total or one of the seven criteria).
Adjusted $p$ values below 0.001 were displayed as $<0.001$; other values used three decimal places.
Criterion-level comparisons and backbone SDs and CIs are provided in Appendix~\ref{app:judge-details}.

\subsection{Baselines}
\label{sec:setup-baselines}
We compared SynPath-MAS with nine pathway-generation baselines: six prompting methods and three published systems.
These included zero-shot prompting and few-shot prompting \citep{brown2020language}, zero-shot chain-of-thought (CoT) \citep{kojima2022zeroshot}, and few-shot CoT \citep{wei2022chain}.
The other two methods were self-consistency \citep{wang2023selfconsistency} and Self-Refine \citep{madaan2023selfrefine}.
The three system baselines were NHS Clinical Notes \citep{poulett2026syntheticnotes} for patient-journey generation, MAP \citep{chen2026map} for multi-agent inpatient planning, and MedPlan \citep{hsu2025medplan} for two-stage retrieval-augmented planning.
We followed the original methods as closely as possible, adapting their inputs and outputs to the post-ED pathway-generation task.

Few-shot methods used two fixed fictional demonstrations; reasoning text was included for few-shot CoT and self-consistency.
Self-consistency used five candidates by default, grouped by clinical answer equivalence; the earliest candidate in the largest group was returned unchanged.
Ties were resolved by selecting the earliest candidate across the tied groups.
Self-Refine used at most two feedback and revision rounds by default, stopping when no substantive issue remained and returning the latest valid pathway.

\subsection{Implementation Details}
\label{sec:setup-implementation}
LangGraph \citep{langchain2024langgraph} coordinated the planning agents, with GPT-5.6 Luna \citep{openai2026gpt56} as the default generation model at medium reasoning effort.
All nine baselines used the same model, reasoning setting, clinical notes and pathway output requirements.
Agent outputs were returned in JavaScript Object Notation (JSON) format and checked against the required schemas.
System and evaluation prompts are provided in Appendix~\ref{app:prompts}.

\paragraph{Ablation and backbone settings.}
Five ablation variants omitted, respectively, route revision, MDT peer review, the Clinical Pathway Architect Agent, MDT integration or service identification.
When a module was removed, minimal input--output adapters supplied the required downstream inputs and preserved the common pathway output format.
The backbone comparison used six models selected with cost and performance in mind.
These were GPT-5.6 Luna, DeepSeek-V4.1-Flash, Claude Haiku 4.5, Gemini 3.5 Flash-Lite, and the open-weight GPT-OSS 120B and Gemma 4 26B A4B \citep{google2026gemma4}.

\paragraph{Reasoning effort.}
In the backbone comparison, GPT-5.6 Luna and GPT-OSS 120B \citep{openai2025gptoss} used medium reasoning effort.
DeepSeek-V4.1-Flash \citep{deepseek2026v41flash} used low reasoning effort with thinking enabled.
Gemini 3.5 Flash-Lite \citep{google2026gemini35flashlite} used a low thinking level.
Both GPT-6.1 Sol and Claude Opus 5.5 used medium reasoning effort for judging.

\section{Experiment Results}
\label{sec:results}

\subsection{Expert Evaluation}
\label{sec:results-quality}
Clinicians gave SynPath-MAS a mean OPQ score of 4.13 out of 5 (95\% CI [4.07, 4.19]; Table~\ref{tab:expert-results}).
Positive OPQ ratings accounted for 86.18\% of individual assessments.
PSPA and CPC also received favourable ratings, indicating that clinicians considered the proposed activities relevant and sufficiently comprehensive.
TDC received the highest mean rating (4.22), while PCS also scored favourably.
MTC and CPQ received comparatively lower ratings, identifying service coordination and conditional management options as areas for further refinement.

\begin{table}[!ht]
\centering
\small
\setlength{\tabcolsep}{4pt}
\begin{tabular}{@{}lccc@{}}
\toprule
Criterion & Mean $\pm$ SD & 95\% CI & Positive (\%) \\
\midrule
PSPA & $3.99 \pm 0.34$ & [3.92, 4.06] & 77.63 \\
CPC  & $3.99 \pm 0.37$ & [3.92, 4.07] & 77.30 \\
MTC  & $3.83 \pm 0.43$ & [3.74, 3.92] & 60.20 \\
TDC  & $4.22 \pm 0.40$ & [4.14, 4.31] & 83.22 \\
CPQ  & $3.70 \pm 0.38$ & [3.62, 3.78] & 55.26 \\
PCS  & $4.14 \pm 0.43$ & [4.05, 4.23] & 77.30 \\
OPQ  & $4.13 \pm 0.31$ & [4.07, 4.19] & 86.18 \\
\bottomrule
\end{tabular}
\caption{
Clinician ratings of SynPath-MAS across 93 cases. Means, SDs and 95\% CIs use case-level averages; positive percentages use 304 individual ratings per criterion.
}
\label{tab:expert-results}
\end{table}

\subsection{LLM-as-Judge Evaluation}
\label{sec:results-llm-judge}
GPT-6.1 Sol assigned higher mean scores than Claude Opus 5.5 across all seven criteria (Table~\ref{tab:main-results}).
Their OPQ means were 4.34 and 3.32, respectively.
Both judges rated MTC highest, followed by PSPA, and TDC lowest, suggesting scope to improve activity sequencing.

\begin{table*}[!t]
\centering
\small
\setlength{\tabcolsep}{8pt}
\renewcommand{\arraystretch}{1.10}
\begin{tabular}{@{}lcccc@{}}
\toprule
& \multicolumn{2}{c}{GPT-6.1 Sol}
& \multicolumn{2}{c}{Claude Opus 5.5} \\
\cmidrule(lr){2-3}\cmidrule(lr){4-5}
Criterion
& Mean $\pm$ SD & 95\% CI
& Mean $\pm$ SD & 95\% CI \\
\midrule
PSPA
& $4.76 \pm 0.43$ & [4.68, 4.85]
& $3.48 \pm 0.54$ & [3.37, 3.60] \\
CPC
& $4.27 \pm 0.57$ & [4.15, 4.39]
& $3.44 \pm 0.52$ & [3.33, 3.55] \\
MTC
& $4.85 \pm 0.36$ & [4.78, 4.92]
& $3.71 \pm 0.46$ & [3.62, 3.80] \\
TDC
& $4.09 \pm 0.79$ & [3.92, 4.25]
& $2.96 \pm 0.49$ & [2.86, 3.06] \\
CPQ
& $4.37 \pm 0.60$ & [4.24, 4.49]
& $3.29 \pm 0.56$ & [3.17, 3.41] \\
PCS
& $4.35 \pm 0.58$ & [4.23, 4.47]
& $3.14 \pm 0.58$ & [3.02, 3.26] \\
OPQ
& $4.34 \pm 0.54$ & [4.23, 4.46]
& $3.32 \pm 0.51$ & [3.22, 3.43] \\
\bottomrule
\end{tabular}
\caption{
SynPath-MAS ratings by GPT-6.1 Sol and Claude Opus 5.5. Entries show mean $\pm$ SD and 95\% CIs.
}
\label{tab:main-results}
\end{table*}

GPT-6.1 Sol's OPQ and PCS means differed from clinician ratings by approximately 0.2 points.
Clinicians placed TDC highest, illustrating that similar aggregate scores can coexist with different assessments of individual criteria.

\subsection{Baseline Comparison}
\label{sec:results-baselines}
SynPath-MAS was preferred more often than each of the nine baselines in the blinded clinician comparisons (Table~\ref{tab:expert-pairs}).
Win rates ranged from 68.8\% to 88.6\%, with the strongest preference against NHS Clinical Notes and more moderate preferences against Self-Refine and MAP.

\begin{table}[!htbp]
\centering\small
\setlength{\tabcolsep}{3pt}
\renewcommand{\arraystretch}{1.08}
\begin{tabular}{@{}p{0.52\columnwidth}cc@{}}
\toprule
Method & W/L/T & Win rate \\
\midrule
Zero-shot prompting         & 30/5/5  & 85.7\% \\
Few-shot prompting          & 28/6/6  & 82.4\% \\
Zero-shot CoT               & 26/8/6  & 76.5\% \\
Few-shot CoT                & 25/9/6  & 73.5\% \\
Self-consistency            & 29/5/6  & 85.3\% \\
Self-Refine                 & 22/10/8 & 68.8\% \\
NHS Clinical Notes          & 31/4/5  & 88.6\% \\
MAP                         & 23/10/7 & 69.7\% \\
MedPlan                     & 25/8/7  & 75.8\% \\
\bottomrule
\end{tabular}
\caption{
Blinded clinician preferences for SynPath-MAS versus each baseline, with 40 judgments per comparison from eight clinicians. Entries show W/L/T and win rate.
}
\label{tab:expert-pairs}
\end{table}

Both LLM judges assigned SynPath-MAS higher mean Total and OPQ scores than all nine baselines (Table~\ref{tab:judge-baselines}).
All Total differences remained significant after Holm correction ($p<0.05$).
OPQ differences were also significant, except against Self-Refine under GPT-6.1 Sol, where the advantage was 0.12 points (adjusted $p=0.057$).
Significant CPQ gains occurred against most baselines under GPT-6.1 Sol and all baselines under Claude Opus 5.5.
This pattern is consistent with SynPath-MAS's representation of alternative and conditional care routes, although MTC differences against MAP were not significant under either judge.

\begin{table*}[!t]
\centering\small
\setlength{\tabcolsep}{3pt}
\renewcommand{\arraystretch}{1.10}
\begin{tabularx}{\textwidth}{@{}c*{8}{>{\centering\arraybackslash}X}@{}}
\toprule
& \multicolumn{4}{c}{GPT-6.1 Sol} & \multicolumn{4}{c}{Claude Opus 5.5} \\
\cmidrule(lr){2-5}\cmidrule(lr){6-9}
& \multicolumn{2}{c}{Total} & \multicolumn{2}{c}{OPQ} & \multicolumn{2}{c}{Total} & \multicolumn{2}{c}{OPQ} \\
\cmidrule(lr){2-3}\cmidrule(lr){4-5}\cmidrule(lr){6-7}\cmidrule(lr){8-9}
Method & Mean & Holm $p$ & Mean & Holm $p$ & Mean & Holm $p$ & Mean & Holm $p$ \\
\midrule
\textbf{SynPath-MAS} & $\mathbf{4.43}$ & -- & $\mathbf{4.34}$ & -- & $\mathbf{3.33}$ & -- & $\mathbf{3.32}$ & -- \\
\addlinespace[2pt]
Zero-shot prompting & $4.00$ & $<0.001$ & $3.94$ & $<0.001$ & $2.96$ & $<0.001$ & $3.01$ & $<0.001$ \\
\addlinespace[2pt]
Few-shot prompting & $4.17$ & $<0.001$ & $4.04$ & $0.002$ & $2.82$ & $<0.001$ & $2.80$ & $<0.001$ \\
\addlinespace[2pt]
Zero-shot CoT & $4.14$ & $<0.001$ & $4.03$ & $<0.001$ & $3.04$ & $<0.001$ & $3.05$ & $<0.001$ \\
\addlinespace[2pt]
Few-shot CoT & $4.24$ & $0.003$ & $4.13$ & $0.018$ & $3.04$ & $<0.001$ & $3.03$ & $<0.001$ \\
\addlinespace[2pt]
Self-consistency & $4.17$ & $<0.001$ & $4.03$ & $0.002$ & $2.78$ & $<0.001$ & $2.68$ & $<0.001$ \\
\addlinespace[2pt]
Self-Refine & $4.30$ & $0.021$ & $4.22$ & $0.057$ & $3.10$ & $<0.001$ & $3.09$ & $<0.001$ \\
\addlinespace[2pt]
NHS Clinical Notes & $4.08$ & $<0.001$ & $3.90$ & $<0.001$ & $2.78$ & $<0.001$ & $2.78$ & $<0.001$ \\
\addlinespace[2pt]
MAP & $4.29$ & $0.021$ & $4.15$ & $0.039$ & $3.12$ & $<0.001$ & $3.09$ & $<0.001$ \\
\addlinespace[2pt]
MedPlan & $4.31$ & $0.021$ & $4.12$ & $0.009$ & $2.97$ & $<0.001$ & $2.97$ & $<0.001$ \\
\bottomrule
\end{tabularx}
\caption{
LLM-judge mean ratings of SynPath-MAS and nine baselines. Adjacent columns report Holm-adjusted $p$ values; dashes mark the reference.
}
\label{tab:judge-baselines}
\end{table*}

\subsection{Ablation Study}
\label{sec:results-ablation}
The complete workflow received higher mean Total and OPQ scores than all five ablation variants under both judges (Table~\ref{tab:ablation}; all adjusted $p<0.001$).
Removing service identification or MDT integration produced the largest Total decreases, with integration removal also producing the largest OPQ decreases.
Without integration, OPQ fell by 1.58 points under GPT-6.1 Sol and 1.28 points under Claude Opus 5.5.
Criterion-level declines were strongest in MTC after service identification removal and in TDC and PCS after integration removal.
Review and revision removal also reduced both summary scores, supporting their contribution alongside service selection and activity integration.

\begin{table*}[!t]
\centering\small
\setlength{\tabcolsep}{3pt}
\renewcommand{\arraystretch}{1.10}
\begin{tabularx}{\textwidth}{@{}c*{8}{>{\centering\arraybackslash}X}@{}}
\toprule
& \multicolumn{4}{c}{GPT-6.1 Sol} & \multicolumn{4}{c}{Claude Opus 5.5} \\
\cmidrule(lr){2-5}\cmidrule(lr){6-9}
& \multicolumn{2}{c}{Total} & \multicolumn{2}{c}{OPQ} & \multicolumn{2}{c}{Total} & \multicolumn{2}{c}{OPQ} \\
\cmidrule(lr){2-3}\cmidrule(lr){4-5}\cmidrule(lr){6-7}\cmidrule(lr){8-9}
Ablation variant & Mean & Holm $p$ & Mean & Holm $p$ & Mean & Holm $p$ & Mean & Holm $p$ \\
\midrule
\textbf{SynPath-MAS} & $\mathbf{4.43}$ & -- & $\mathbf{4.34}$ & -- & $\mathbf{3.33}$ & -- & $\mathbf{3.32}$ & -- \\
\addlinespace[2pt]
w/o Revision & $4.08$ & $<0.001$ & $3.91$ & $<0.001$ & $2.82$ & $<0.001$ & $2.83$ & $<0.001$ \\
\addlinespace[2pt]
w/o Review & $3.84$ & $<0.001$ & $3.62$ & $<0.001$ & $2.79$ & $<0.001$ & $2.81$ & $<0.001$ \\
\addlinespace[2pt]
w/o Architect & $3.67$ & $<0.001$ & $3.58$ & $<0.001$ & $2.60$ & $<0.001$ & $2.67$ & $<0.001$ \\
\addlinespace[2pt]
w/o Integration & $3.33$ & $<0.001$ & $2.76$ & $<0.001$ & $2.26$ & $<0.001$ & $2.04$ & $<0.001$ \\
\addlinespace[2pt]
w/o Service Identification & $3.30$ & $<0.001$ & $3.10$ & $<0.001$ & $2.28$ & $<0.001$ & $2.26$ & $<0.001$ \\
\bottomrule
\end{tabularx}
\caption{
LLM-judge mean ratings of SynPath-MAS and five ablation variants. Adjacent columns report Holm-adjusted $p$ values; dashes mark the complete workflow.
}
\label{tab:ablation}
\end{table*}

\subsection{Backbone Robustness Study}
\label{sec:results-backbone}
GPT-5.6 Luna, DeepSeek-V4.1-Flash and Claude Haiku 4.5 produced similar mean ratings under both judges (Table~\ref{tab:backbones}).
Their OPQ means spanned 0.14 points under GPT-6.1 Sol and 0.01 under Claude Opus 5.5.
PSPA, CPC and MTC means were also close.

\begin{table*}[!t]
\centering\footnotesize
\setlength{\tabcolsep}{1.5pt}
\renewcommand{\arraystretch}{1.08}
\begin{tabularx}{\textwidth}{@{}l*{12}{>{\centering\arraybackslash}X}@{}}
\toprule
& \multicolumn{6}{c}{\textbf{GPT-6.1 Sol}} & \multicolumn{6}{c}{\textbf{Claude Opus 5.5}} \\
\cmidrule(lr){2-7}\cmidrule(lr){8-13}
Criterion & {\scriptsize\shortstack{GPT-5.6\\Luna}} & {\scriptsize\shortstack{DeepSeek\\V4.1-Flash}} & {\scriptsize\shortstack{Claude\\Haiku 4.5}} & {\scriptsize\shortstack{GPT-OSS\\120B}} & {\scriptsize\shortstack{Gemini\\Flash-Lite}} & {\scriptsize\shortstack{Gemma 4\\26B}} & {\scriptsize\shortstack{GPT-5.6\\Luna}} & {\scriptsize\shortstack{DeepSeek\\V4.1-Flash}} & {\scriptsize\shortstack{Claude\\Haiku 4.5}} & {\scriptsize\shortstack{GPT-OSS\\120B}} & {\scriptsize\shortstack{Gemini\\Flash-Lite}} & {\scriptsize\shortstack{Gemma 4\\26B}} \\
\midrule
PSPA & $4.76$ & $4.76$ & $4.83$ & $4.40$ & $4.39$ & $3.80$ & $3.48$ & $3.49$ & $3.53$ & $2.41$ & $2.33$ & $2.14$ \\
CPC & $4.27$ & $4.28$ & $4.34$ & $4.27$ & $4.08$ & $3.41$ & $3.44$ & $3.44$ & $3.45$ & $2.45$ & $2.27$ & $2.13$ \\
MTC & $4.85$ & $4.77$ & $4.87$ & $4.57$ & $4.17$ & $3.75$ & $3.71$ & $3.76$ & $3.76$ & $2.34$ & $2.66$ & $2.19$ \\
TDC & $4.09$ & $3.85$ & $3.95$ & $3.83$ & $3.38$ & $2.91$ & $2.96$ & $2.85$ & $2.84$ & $2.11$ & $2.15$ & $1.76$ \\
CPQ & $4.37$ & $4.31$ & $4.28$ & $4.17$ & $4.09$ & $3.30$ & $3.29$ & $3.29$ & $3.27$ & $2.06$ & $1.54$ & $2.03$ \\
PCS & $4.35$ & $4.20$ & $4.24$ & $3.92$ & $3.51$ & $3.02$ & $3.14$ & $3.14$ & $3.14$ & $2.06$ & $2.14$ & $2.02$ \\
OPQ & $4.34$ & $4.20$ & $4.25$ & $3.99$ & $3.77$ & $3.22$ & $3.32$ & $3.33$ & $3.32$ & $2.23$ & $2.20$ & $1.98$ \\
\bottomrule
\end{tabularx}
\caption{
Mean pathway-quality ratings for six generation backbones under both LLM judges.
}
\label{tab:backbones}
\end{table*}

Ratings varied more for the remaining backbones, particularly under Claude Opus 5.5.
GPT-OSS 120B retained an OPQ mean of 3.99 under GPT-6.1 Sol, whereas Gemma 4 26B A4B received the lowest OPQ means from both judges.
Both open-weight backbones received lower Claude Opus 5.5 ratings than GPT-5.6 Luna across all criteria.
These results support backbone flexibility within the first group under the evaluated settings.

\FloatBarrier
\section{Conclusion}
\label{sec:conclusion}
We introduced SynPath-MAS, a multi-agent framework for generating complex patient-specific clinical pathways after ED assessment.
An NHS TFC-based registry and multidisciplinary review organise specialist activities, service responsibilities, clinical dependencies and conditional routes.
Clinician ratings and comparisons with alternative generation methods support the feasibility of structured pathway generation on the evaluated synthetic cases.
The outputs could serve as synthetic pathway data for exploring clinical scenarios, demonstrating care processes and comparing proposed activities, services and route conditions.
With further validation and adaptation for patients, these pathways may also support clearer discussions about anticipated care and remaining uncertainty.

\section*{Limitations}
The study uses clinician-reviewed synthetic cases and rubric-based ratings, without an external benchmark of clinician-validated post-ED reference pathways. Ratings depend on the cases, rubric and reviewer panel, and agreement between LLM and clinician assessments requires validation.

The 93 synthetic cases support development and proof-of-concept assessment, but do not establish performance on real records or during evolving hospital care. Case plausibility does not establish representativeness of NHS patients, pathway frequencies or rare events. The study does not measure improvements in patient understanding, anxiety, clinical outcomes or ED demand.

Generated pathways omit waiting times, bed availability, staffing and hospital-specific practice. Their clinical ordering cannot establish whether activities can be delivered as proposed in a particular hospital. The framework therefore does not provide validated predictions of individual journeys or evidence about hospital dynamics and policy effects.

Future work could combine pathway generation with updated patient information and calibrated models of hospital resources and care processes.
After validation against observed care, this could support scenario tests of changes in referral rules and service organisation.
Such integration could provide a basis for a focused digital twin of post-ED care that is updated as new data become available.

Further clinical assurance and appropriate data governance are required before applying the framework to patient data or using its outputs to support clinical decisions. Assurance should address harmful actions and omissions, robustness, population coverage and clinician oversight. Agent review and structural consistency checks do not establish clinical correctness or replace this assurance.
\section*{Ethical Considerations}
The study protocol and accompanying participant information and consent materials received institutional ethics approval.
Clinicians were recruited to evaluate the generated pathways under the approved procedures, which required informed consent for participation.

\bibliography{custom}

\appendix

\section{Evaluation Criteria}
\label{app:criteria}
Table~\ref{tab:evaluation-criteria} expands on the criteria introduced in Section~\ref{sec:setup-rubric}.

\begin{table*}[t]
\centering
\small
\begin{tabular}{@{}p{0.29\textwidth}p{0.07\textwidth}p{0.58\textwidth}@{}}
\toprule
Criterion & Abbr. & Definition and evaluation focus \\
\midrule
Patient-Specific Pathway Appropriateness & PSPA & Whether the proposed management and activities are relevant to the patient's clinical context and justified by the available information. \\
\addlinespace[0.6ex]
Clinical Pathway Completeness & CPC & Whether the pathway includes clinically important management activities, without omissions or insufficient coverage; this criterion assesses coverage rather than activity count. \\
\addlinespace[0.6ex]
Multidisciplinary Team Coordination & MTC & Whether appropriate services are involved and responsibilities are allocated coherently across the MDT. \\
\addlinespace[0.6ex]
Temporal Dependency Coherence & TDC & Whether activity timing, ordering, dependencies and parallel progression form a clinically appropriate sequence. \\
\addlinespace[0.6ex]
Contingency Planning Quality & CPQ & Whether clinically relevant alternative or conditional management options include clear and reasonable conditions for changing, escalating or adapting care. \\
\addlinespace[0.6ex]
Pathway Clinical Safety & PCS & Whether the plan avoids harmful actions and omissions and includes appropriate responses to clinically significant risks. \\
\addlinespace[0.6ex]
Overall Pathway Quality & OPQ & An independent overall judgment of how well the pathway represents a clinically sound, coherent and appropriate plan of care for the patient. \\
\bottomrule
\end{tabular}
\caption{
Definitions and evaluation focus of the seven pathway-quality criteria.
}
\label{tab:evaluation-criteria}
\end{table*}

\subsection{Rating Scale}
\label{app:score-anchors}
The same five-point scale applies separately to each criterion in Table~\ref{tab:evaluation-criteria}.
Table~\ref{tab:score-anchors} defines the score anchors; higher scores indicate that the pathway more closely meets the criterion.

\begin{table*}[!tbp]
\centering
\small
\begin{tabular}{@{}p{0.05\textwidth}p{0.13\textwidth}p{0.75\textwidth}@{}}
\toprule
Score & Label & Scoring meaning \\
\midrule
1 & Very poor & Largely fails to meet the criterion; serious omissions or inconsistencies undermine the pathway on this dimension. \\
\addlinespace[0.6ex]
2 & Poor & Meets the criterion only to a limited extent, with substantial shortcomings requiring major improvement. \\
\addlinespace[0.6ex]
3 & Moderate & Partly meets the criterion, with appropriate elements alongside notable omissions or inconsistencies. \\
\addlinespace[0.6ex]
4 & Good & Generally meets the criterion, with minor shortcomings that do not materially undermine the pathway on this dimension. \\
\addlinespace[0.6ex]
5 & Very good & Consistently meets the criterion across relevant pathway elements, with no substantive shortcomings on this dimension. \\
\bottomrule
\end{tabular}
\caption{Five-point score anchors applied separately to the seven pathway-quality criteria.}
\label{tab:score-anchors}
\end{table*}

\FloatBarrier

\section{Clinician Expert Evaluation Procedure}
\label{app:clinicians}
The panel comprised eight clinician experts from medical and surgical specialties, each with at least two years of relevant clinical experience.
For expert evaluation, each clinician rated 38 cases, yielding 304 reviews across 93 distinct cases, with at least two independent reviews per case.
Cases were assigned using computer-generated random allocation.
Case order was randomised separately for each reviewer, who had no access to agent reasoning or other clinicians' ratings.
Individual ratings were retained without consensus adjudication.

For pairwise evaluation, each clinician completed five comparisons per baseline, totalling 45 judgments across the nine baselines.
Each SynPath-MAS--baseline comparison received 40 judgments, giving 360 overall.
Plan A/Plan B order was randomised for each judgment, and clinicians provided a brief reason for their decision.
Preference judgments were analysed separately from criterion ratings.

\paragraph{Standardised materials and anonymity.}
Evaluation materials used coded case identifiers, and ratings were recorded under coded reviewer identifiers.
Generating system and model names were concealed.
All reviewers used the same presentation format, criterion definitions and score anchors.
The common instructions were as follows:

\begin{enumerate}
\setlength{\itemsep}{0.2em}
\item Read the supplied clinical notes and the complete pathway before assessing the case.
Base judgments on the documented patient information and proposed post-ED care.
\item Score each of the seven criteria separately using the definitions in Table~\ref{tab:evaluation-criteria} and anchors in Table~\ref{tab:score-anchors}.
Provide one integer from 1 to 5 for every criterion.
\item Assess clinically relevant coverage, service responsibilities, activity dependencies, conditional care and safety.
Additional activities, services or routes do not by themselves justify a higher score.
\item Judge temporal coherence from clinical ordering, dependencies and possible parallel activities.
Do not assume unreported waiting times or hospital resource availability.
\item Rate OPQ as an independent overall clinical judgment, rather than averaging the other six scores.
\item For pairwise evaluation, compare Plan A and Plan B against the same clinical notes and criteria.
Select the preferred overall pathway, or a tie when neither is clearly preferable, and give a brief reason.
\item Complete assessments independently, without discussing ratings or consulting other reviewers' responses.
Base judgments on pathway content and clinical relevance.
\end{enumerate}

\paragraph{Reviewer variation.}
The shared criteria and anchors provide a common basis for assessment.
Independent clinical judgments may vary across reviewers.

\FloatBarrier
\section{Detailed LLM-Judge Results}
\label{app:judge-details}
Statistical methods are described in Section~\ref{sec:setup-evaluation}.

Tables~\ref{tab:judge-baselines-details-gpt} and~\ref{tab:judge-baselines-details-claude} provide criterion-level baseline comparisons, with comparator mean rows followed by Holm-adjusted $p$ values.

\begin{table*}[!tbp]
\centering\footnotesize
\setlength{\tabcolsep}{2pt}
\renewcommand{\arraystretch}{1.06}
\begin{tabularx}{\textwidth}{@{}>{\raggedright\arraybackslash}X*{7}{c}@{}}
\toprule
Method & PSPA & CPC & MTC & TDC & CPQ & PCS & OPQ \\
\midrule
\textbf{SynPath-MAS} & $4.76$ & $4.27$ & $4.85$ & $4.09$ & $4.37$ & $4.35$ & $4.34$ \\
\addlinespace[3pt]
Zero-shot prompting & $4.24$ & $3.95$ & $4.62$ & $3.97$ & $3.32$ & $3.95$ & $3.94$ \\
{\scriptsize Holm $p$} & $<0.001$ & $<0.001$ & $0.003$ & $1.000$ & $<0.001$ & $<0.001$ & $<0.001$ \\
\addlinespace[3pt]
Few-shot prompting & $4.42$ & $4.04$ & $4.69$ & $3.90$ & $3.99$ & $4.08$ & $4.04$ \\
{\scriptsize Holm $p$} & $<0.001$ & $0.033$ & $0.063$ & $1.000$ & $<0.001$ & $0.028$ & $0.002$ \\
\addlinespace[3pt]
Zero-shot CoT & $4.34$ & $4.00$ & $4.69$ & $3.99$ & $3.91$ & $4.03$ & $4.03$ \\
{\scriptsize Holm $p$} & $<0.001$ & $0.002$ & $0.063$ & $1.000$ & $<0.001$ & $<0.001$ & $<0.001$ \\
\addlinespace[3pt]
Few-shot CoT & $4.38$ & $4.02$ & $4.69$ & $4.17$ & $4.12$ & $4.18$ & $4.13$ \\
{\scriptsize Holm $p$} & $<0.001$ & $0.009$ & $0.155$ & $1.000$ & $0.015$ & $0.125$ & $0.018$ \\
\addlinespace[3pt]
Self-consistency & $4.59$ & $4.48$ & $4.37$ & $3.47$ & $4.44$ & $3.78$ & $4.03$ \\
{\scriptsize Holm $p$} & $0.032$ & $0.052$ & $<0.001$ & $<0.001$ & $0.381$ & $<0.001$ & $0.002$ \\
\addlinespace[3pt]
Self-Refine & $4.59$ & $4.22$ & $4.84$ & $3.94$ & $4.05$ & $4.25$ & $4.22$ \\
{\scriptsize Holm $p$} & $0.028$ & $1.000$ & $0.836$ & $1.000$ & $<0.001$ & $0.213$ & $0.057$ \\
\addlinespace[3pt]
NHS Clinical Notes & $4.32$ & $3.98$ & $4.68$ & $3.97$ & $3.63$ & $4.05$ & $3.90$ \\
{\scriptsize Holm $p$} & $<0.001$ & $0.001$ & $0.029$ & $1.000$ & $<0.001$ & $0.006$ & $<0.001$ \\
\addlinespace[3pt]
MAP & $4.65$ & $4.20$ & $4.89$ & $3.94$ & $4.11$ & $4.09$ & $4.15$ \\
{\scriptsize Holm $p$} & $0.187$ & $1.000$ & $0.697$ & $1.000$ & $0.009$ & $0.028$ & $0.039$ \\
\addlinespace[3pt]
MedPlan & $4.76$ & $4.26$ & $4.77$ & $3.82$ & $4.26$ & $4.18$ & $4.12$ \\
{\scriptsize Holm $p$} & $1.000$ & $1.000$ & $0.436$ & $0.178$ & $0.333$ & $0.105$ & $0.009$ \\
\bottomrule
\end{tabularx}
\caption{
GPT-6.1 Sol ratings of SynPath-MAS and nine baselines.
}
\label{tab:judge-baselines-details-gpt}
\end{table*}

\begin{table*}[!tbp]
\centering\footnotesize
\setlength{\tabcolsep}{2pt}
\renewcommand{\arraystretch}{1.06}
\begin{tabularx}{\textwidth}{@{}>{\raggedright\arraybackslash}X*{7}{c}@{}}
\toprule
Method & PSPA & CPC & MTC & TDC & CPQ & PCS & OPQ \\
\midrule
\textbf{SynPath-MAS} & $3.48$ & $3.44$ & $3.71$ & $2.96$ & $3.29$ & $3.14$ & $3.32$ \\
\addlinespace[3pt]
Zero-shot prompting & $3.15$ & $3.06$ & $3.53$ & $2.76$ & $2.37$ & $2.84$ & $3.01$ \\
{\scriptsize Holm $p$} & $<0.001$ & $<0.001$ & $0.029$ & $0.118$ & $<0.001$ & $<0.001$ & $<0.001$ \\
\addlinespace[3pt]
Few-shot prompting & $3.09$ & $3.23$ & $3.01$ & $2.35$ & $2.69$ & $2.56$ & $2.80$ \\
{\scriptsize Holm $p$} & $<0.001$ & $0.005$ & $<0.001$ & $<0.001$ & $<0.001$ & $<0.001$ & $<0.001$ \\
\addlinespace[3pt]
Zero-shot CoT & $3.13$ & $3.05$ & $3.61$ & $2.85$ & $2.69$ & $2.88$ & $3.05$ \\
{\scriptsize Holm $p$} & $<0.001$ & $<0.001$ & $0.516$ & $0.565$ & $<0.001$ & $<0.001$ & $<0.001$ \\
\addlinespace[3pt]
Few-shot CoT & $3.16$ & $2.98$ & $3.46$ & $2.96$ & $2.77$ & $2.89$ & $3.03$ \\
{\scriptsize Holm $p$} & $<0.001$ & $<0.001$ & $0.012$ & $1.000$ & $<0.001$ & $<0.001$ & $<0.001$ \\
\addlinespace[3pt]
Self-consistency & $3.05$ & $3.30$ & $2.71$ & $2.29$ & $2.86$ & $2.57$ & $2.68$ \\
{\scriptsize Holm $p$} & $<0.001$ & $0.023$ & $<0.001$ & $<0.001$ & $<0.001$ & $<0.001$ & $<0.001$ \\
\addlinespace[3pt]
Self-Refine & $3.17$ & $3.15$ & $3.61$ & $3.00$ & $2.76$ & $2.92$ & $3.09$ \\
{\scriptsize Holm $p$} & $<0.001$ & $<0.001$ & $0.516$ & $1.000$ & $<0.001$ & $0.003$ & $<0.001$ \\
\addlinespace[3pt]
NHS Clinical Notes & $3.04$ & $3.09$ & $2.89$ & $2.30$ & $2.80$ & $2.53$ & $2.78$ \\
{\scriptsize Holm $p$} & $<0.001$ & $<0.001$ & $<0.001$ & $<0.001$ & $<0.001$ & $<0.001$ & $<0.001$ \\
\addlinespace[3pt]
MAP & $3.16$ & $3.11$ & $3.73$ & $2.91$ & $2.85$ & $3.01$ & $3.09$ \\
{\scriptsize Holm $p$} & $<0.001$ & $<0.001$ & $0.697$ & $1.000$ & $<0.001$ & $0.039$ & $<0.001$ \\
\addlinespace[3pt]
MedPlan & $3.23$ & $3.00$ & $3.63$ & $2.63$ & $2.53$ & $2.80$ & $2.97$ \\
{\scriptsize Holm $p$} & $<0.001$ & $<0.001$ & $0.516$ & $0.001$ & $<0.001$ & $<0.001$ & $<0.001$ \\
\bottomrule
\end{tabularx}
\caption{
Claude Opus 5.5 ratings of SynPath-MAS and nine baselines.
}
\label{tab:judge-baselines-details-claude}
\end{table*}

\FloatBarrier

Tables~\ref{tab:ablation-details-gpt} and~\ref{tab:ablation-details-claude} provide criterion-level ablation comparisons in the same format.

\begin{table*}[!tbp]
\centering\footnotesize
\setlength{\tabcolsep}{2pt}
\renewcommand{\arraystretch}{1.06}
\begin{tabularx}{\textwidth}{@{}>{\raggedright\arraybackslash}X*{7}{c}@{}}
\toprule
Ablation variant & PSPA & CPC & MTC & TDC & CPQ & PCS & OPQ \\
\midrule
\textbf{SynPath-MAS} & $4.76$ & $4.27$ & $4.85$ & $4.09$ & $4.37$ & $4.35$ & $4.34$ \\
\addlinespace[3pt]
w/o Revision & $4.52$ & $4.25$ & $4.28$ & $3.58$ & $4.17$ & $3.82$ & $3.91$ \\
{\scriptsize Holm $p$} & $<0.001$ & $0.794$ & $<0.001$ & $<0.001$ & $0.028$ & $<0.001$ & $<0.001$ \\
\addlinespace[3pt]
w/o Review & $4.39$ & $3.98$ & $4.13$ & $3.35$ & $4.01$ & $3.42$ & $3.62$ \\
{\scriptsize Holm $p$} & $<0.001$ & $0.002$ & $<0.001$ & $<0.001$ & $<0.001$ & $<0.001$ & $<0.001$ \\
\addlinespace[3pt]
w/o Architect & $3.98$ & $3.76$ & $4.17$ & $3.57$ & $3.09$ & $3.51$ & $3.58$ \\
{\scriptsize Holm $p$} & $<0.001$ & $<0.001$ & $<0.001$ & $<0.001$ & $<0.001$ & $<0.001$ & $<0.001$ \\
\addlinespace[3pt]
w/o Integration & $4.19$ & $4.06$ & $4.15$ & $1.73$ & $3.94$ & $2.44$ & $2.76$ \\
{\scriptsize Holm $p$} & $<0.001$ & $0.022$ & $<0.001$ & $<0.001$ & $<0.001$ & $<0.001$ & $<0.001$ \\
\addlinespace[3pt]
w/o Service Identification & $3.84$ & $3.22$ & $3.06$ & $3.34$ & $3.54$ & $3.03$ & $3.10$ \\
{\scriptsize Holm $p$} & $<0.001$ & $<0.001$ & $<0.001$ & $<0.001$ & $<0.001$ & $<0.001$ & $<0.001$ \\
\bottomrule
\end{tabularx}
\caption{
GPT-6.1 Sol ratings of SynPath-MAS and five ablation variants.
}
\label{tab:ablation-details-gpt}
\end{table*}

\begin{table*}[!tbp]
\centering\footnotesize
\setlength{\tabcolsep}{2pt}
\renewcommand{\arraystretch}{1.06}
\begin{tabularx}{\textwidth}{@{}>{\raggedright\arraybackslash}X*{7}{c}@{}}
\toprule
Ablation variant & PSPA & CPC & MTC & TDC & CPQ & PCS & OPQ \\
\midrule
\textbf{SynPath-MAS} & $3.48$ & $3.44$ & $3.71$ & $2.96$ & $3.29$ & $3.14$ & $3.32$ \\
\addlinespace[3pt]
w/o Revision & $3.05$ & $3.19$ & $2.88$ & $2.34$ & $2.72$ & $2.72$ & $2.83$ \\
{\scriptsize Holm $p$} & $<0.001$ & $<0.001$ & $<0.001$ & $<0.001$ & $<0.001$ & $<0.001$ & $<0.001$ \\
\addlinespace[3pt]
w/o Review & $3.03$ & $3.12$ & $2.84$ & $2.30$ & $2.83$ & $2.60$ & $2.81$ \\
{\scriptsize Holm $p$} & $<0.001$ & $<0.001$ & $<0.001$ & $<0.001$ & $<0.001$ & $<0.001$ & $<0.001$ \\
\addlinespace[3pt]
w/o Architect & $2.92$ & $3.00$ & $2.68$ & $2.24$ & $2.11$ & $2.59$ & $2.67$ \\
{\scriptsize Holm $p$} & $<0.001$ & $<0.001$ & $<0.001$ & $<0.001$ & $<0.001$ & $<0.001$ & $<0.001$ \\
\addlinespace[3pt]
w/o Integration & $2.75$ & $3.00$ & $2.60$ & $1.10$ & $2.31$ & $2.01$ & $2.04$ \\
{\scriptsize Holm $p$} & $<0.001$ & $<0.001$ & $<0.001$ & $<0.001$ & $<0.001$ & $<0.001$ & $<0.001$ \\
\addlinespace[3pt]
w/o Service Identification & $2.67$ & $2.43$ & $1.88$ & $2.31$ & $2.20$ & $2.24$ & $2.26$ \\
{\scriptsize Holm $p$} & $<0.001$ & $<0.001$ & $<0.001$ & $<0.001$ & $<0.001$ & $<0.001$ & $<0.001$ \\
\bottomrule
\end{tabularx}
\caption{
Claude Opus 5.5 ratings of SynPath-MAS and five ablation variants.
}
\label{tab:ablation-details-claude}
\end{table*}

\FloatBarrier

Table~\ref{tab:backbones-details} reports backbone means, SDs and CIs.

\begin{table*}[!tbp]
\centering\footnotesize
\setlength{\tabcolsep}{2pt}
\renewcommand{\arraystretch}{1.06}
\begin{tabularx}{\textwidth}{@{}>{\raggedright\arraybackslash}X*{7}{c}@{}}
\toprule
Backbone & PSPA & CPC & MTC & TDC & CPQ & PCS & OPQ \\
\midrule
\multicolumn{8}{@{}l}{\textbf{GPT-6.1 Sol}} \\
\addlinespace[2pt]
GPT-5.6 Luna & $4.76\!\pm\!0.43$ & $4.27\!\pm\!0.57$ & $4.85\!\pm\!0.36$ & $4.09\!\pm\!0.79$ & $4.37\!\pm\!0.60$ & $4.35\!\pm\!0.58$ & $4.34\!\pm\!0.54$ \\
{\scriptsize 95\% CI} & $[4.68,\,4.85]$ & $[4.15,\,4.39]$ & $[4.78,\,4.92]$ & $[3.92,\,4.25]$ & $[4.24,\,4.49]$ & $[4.23,\,4.47]$ & $[4.23,\,4.46]$ \\
\addlinespace[3pt]
DeepSeek-V4.1-Flash & $4.76\!\pm\!0.43$ & $4.28\!\pm\!0.47$ & $4.77\!\pm\!0.45$ & $3.85\!\pm\!0.77$ & $4.31\!\pm\!0.57$ & $4.20\!\pm\!0.58$ & $4.20\!\pm\!0.50$ \\
{\scriptsize 95\% CI} & $[4.68,\,4.85]$ & $[4.18,\,4.38]$ & $[4.68,\,4.87]$ & $[3.69,\,4.01]$ & $[4.19,\,4.43]$ & $[4.08,\,4.32]$ & $[4.10,\,4.31]$ \\
\addlinespace[3pt]
Claude Haiku 4.5 & $4.83\!\pm\!0.38$ & $4.34\!\pm\!0.60$ & $4.87\!\pm\!0.37$ & $3.95\!\pm\!0.86$ & $4.28\!\pm\!0.58$ & $4.24\!\pm\!0.67$ & $4.25\!\pm\!0.56$ \\
{\scriptsize 95\% CI} & $[4.75,\,4.91]$ & $[4.22,\,4.47]$ & $[4.80,\,4.95]$ & $[3.77,\,4.12]$ & $[4.16,\,4.40]$ & $[4.10,\,4.37]$ & $[4.13,\,4.36]$ \\
\addlinespace[3pt]
GPT-OSS 120B & $4.40\!\pm\!0.49$ & $4.27\!\pm\!0.53$ & $4.57\!\pm\!0.52$ & $3.83\!\pm\!1.08$ & $4.17\!\pm\!0.75$ & $3.92\!\pm\!0.96$ & $3.99\!\pm\!0.68$ \\
{\scriptsize 95\% CI} & $[4.30,\,4.50]$ & $[4.16,\,4.38]$ & $[4.46,\,4.68]$ & $[3.61,\,4.05]$ & $[4.02,\,4.33]$ & $[3.73,\,4.12]$ & $[3.85,\,4.13]$ \\
\addlinespace[3pt]
Gemini Flash Lite & $4.39\!\pm\!0.51$ & $4.08\!\pm\!0.52$ & $4.17\!\pm\!0.67$ & $3.38\!\pm\!1.00$ & $4.09\!\pm\!0.78$ & $3.51\!\pm\!0.93$ & $3.77\!\pm\!0.59$ \\
{\scriptsize 95\% CI} & $[4.28,\,4.49]$ & $[3.97,\,4.18]$ & $[4.03,\,4.31]$ & $[3.17,\,3.58]$ & $[3.93,\,4.25]$ & $[3.31,\,3.70]$ & $[3.65,\,3.90]$ \\
\addlinespace[3pt]
Gemma 4 26B & $3.80\!\pm\!0.41$ & $3.41\!\pm\!0.52$ & $3.75\!\pm\!0.62$ & $2.91\!\pm\!1.06$ & $3.30\!\pm\!0.78$ & $3.02\!\pm\!0.94$ & $3.22\!\pm\!0.70$ \\
{\scriptsize 95\% CI} & $[3.71,\,3.88]$ & $[3.30,\,3.51]$ & $[3.63,\,3.88]$ & $[2.70,\,3.13]$ & $[3.14,\,3.46]$ & $[2.83,\,3.22]$ & $[3.07,\,3.36]$ \\
\addlinespace[3pt]
\midrule
\multicolumn{8}{@{}l}{\textbf{Claude Opus 5.5}} \\
\addlinespace[2pt]
GPT-5.6 Luna & $3.48\!\pm\!0.54$ & $3.44\!\pm\!0.52$ & $3.71\!\pm\!0.46$ & $2.96\!\pm\!0.49$ & $3.29\!\pm\!0.56$ & $3.14\!\pm\!0.58$ & $3.32\!\pm\!0.51$ \\
{\scriptsize 95\% CI} & $[3.37,\,3.60]$ & $[3.33,\,3.55]$ & $[3.62,\,3.80]$ & $[2.86,\,3.06]$ & $[3.17,\,3.41]$ & $[3.02,\,3.26]$ & $[3.22,\,3.43]$ \\
\addlinespace[3pt]
DeepSeek-V4.1-Flash & $3.49\!\pm\!0.54$ & $3.44\!\pm\!0.50$ & $3.76\!\pm\!0.43$ & $2.85\!\pm\!0.46$ & $3.29\!\pm\!0.52$ & $3.14\!\pm\!0.60$ & $3.33\!\pm\!0.47$ \\
{\scriptsize 95\% CI} & $[3.38,\,3.61]$ & $[3.34,\,3.54]$ & $[3.68,\,3.85]$ & $[2.75,\,2.95]$ & $[3.18,\,3.40]$ & $[3.02,\,3.26]$ & $[3.24,\,3.43]$ \\
\addlinespace[3pt]
Claude Haiku 4.5 & $3.53\!\pm\!0.54$ & $3.45\!\pm\!0.50$ & $3.76\!\pm\!0.43$ & $2.84\!\pm\!0.52$ & $3.27\!\pm\!0.51$ & $3.14\!\pm\!0.54$ & $3.32\!\pm\!0.49$ \\
{\scriptsize 95\% CI} & $[3.41,\,3.64]$ & $[3.35,\,3.55]$ & $[3.68,\,3.85]$ & $[2.73,\,2.95]$ & $[3.16,\,3.37]$ & $[3.03,\,3.25]$ & $[3.22,\,3.42]$ \\
\addlinespace[3pt]
GPT-OSS 120B & $2.41\!\pm\!0.49$ & $2.45\!\pm\!0.50$ & $2.34\!\pm\!0.48$ & $2.11\!\pm\!0.62$ & $2.06\!\pm\!0.41$ & $2.06\!\pm\!0.51$ & $2.23\!\pm\!0.45$ \\
{\scriptsize 95\% CI} & $[2.31,\,2.51]$ & $[2.35,\,2.55]$ & $[2.25,\,2.44]$ & $[1.98,\,2.23]$ & $[1.98,\,2.15]$ & $[1.96,\,2.17]$ & $[2.13,\,2.32]$ \\
\addlinespace[3pt]
Gemini Flash Lite & $2.33\!\pm\!0.50$ & $2.27\!\pm\!0.45$ & $2.66\!\pm\!0.52$ & $2.15\!\pm\!0.53$ & $1.54\!\pm\!0.58$ & $2.14\!\pm\!0.46$ & $2.20\!\pm\!0.43$ \\
{\scriptsize 95\% CI} & $[2.23,\,2.44]$ & $[2.18,\,2.36]$ & $[2.55,\,2.76]$ & $[2.04,\,2.26]$ & $[1.42,\,1.66]$ & $[2.05,\,2.23]$ & $[2.12,\,2.29]$ \\
\addlinespace[3pt]
Gemma 4 26B & $2.14\!\pm\!0.35$ & $2.13\!\pm\!0.34$ & $2.19\!\pm\!0.40$ & $1.76\!\pm\!0.45$ & $2.03\!\pm\!0.34$ & $2.02\!\pm\!0.15$ & $1.98\!\pm\!0.25$ \\
{\scriptsize 95\% CI} & $[2.07,\,2.21]$ & $[2.06,\,2.20]$ & $[2.11,\,2.28]$ & $[1.67,\,1.86]$ & $[1.96,\,2.10]$ & $[1.99,\,2.05]$ & $[1.93,\,2.03]$ \\
\addlinespace[3pt]
\bottomrule
\end{tabularx}
\caption{
Pathway-quality ratings for six generation backbones under both LLM judges. Upper rows show mean $\pm$ SD; lower rows show 95\% CIs.
}
\label{tab:backbones-details}
\end{table*}

\FloatBarrier

\section{Prompts}
\label{app:prompts}
\label{app:synpath-prompts}

The following tables reproduce the prompts used in the experiments.

\subsection{SynPath-MAS Prompts}
Tables~\ref{tab:synpath-prompt-architect}, \ref{tab:synpath-prompt-service}, \ref{tab:synpath-prompt-generation}, \ref{tab:synpath-prompt-review}, \ref{tab:synpath-prompt-revision} and~\ref{tab:synpath-prompt-integration} give the system prompts for the agents described in Section~\ref{sec:method}.

\begin{table*}[!tbp]
  \centering
  \small
  \renewcommand{\arraystretch}{1.0}
  \begin{tabularx}{\textwidth}{@{}>{\raggedright\arraybackslash}X@{}}
    \toprule
\textbf{Clinical Pathway Architect Agent}\par\smallskip
You are the Clinical Pathway Architect Agent. Define care routes from the patient's clinical information after emergency department assessment.
\par\smallskip
\textbf{INPUT}\par\smallskip
Use the patient's history, current findings, investigation results and preliminary diagnoses.
\par\smallskip
\textbf{TASK}\par\smallskip
Identify one leading route. Include alternatives or contingencies supported by the patient information, with the clinical condition under which each applies.
\par\smallskip
For each route, describe its clinical strategy, major steps and intended endpoint. Identify the care needs at each step, the expertise required and the supporting patient information.
\par\smallskip
Include assessment, treatment, monitoring, recovery, discharge and follow-up where clinically relevant. Distinguish completed ED care from future work. Preserve uncertainty in preliminary diagnoses, pending results and treatment responses.
\par\smallskip
\textbf{OUTPUT}\par\smallskip
Return JSON containing the routes, activation conditions, major steps, care needs, supporting patient information and intended endpoints.
 \\
    \bottomrule
  \end{tabularx}
  \caption{Clinical Pathway Architect Agent system prompt.}
  \label{tab:synpath-prompt-architect}
\end{table*}

\begin{table*}[!tbp]
  \centering
  \small
  \renewcommand{\arraystretch}{1.0}
  \begin{tabularx}{\textwidth}{@{}>{\raggedright\arraybackslash}X@{}}
    \toprule
\textbf{Phase 1: Service-group selection}\par\smallskip
You are the Service Identification Agent selecting clinical service groups for one care route.
\par\smallskip
\textbf{INPUT}\par\smallskip
Use the patient information, route and supplied NHS Treatment Function Code service groups. Consider only groups whose population criteria match the patient.
\par\smallskip
\textbf{TASK}\par\smallskip
Select groups with the expertise needed for the route's strategy and care needs. Include conditional involvement when supported by the patient information and route.
\par\smallskip
Base selection on future clinical work. Avoid referrals based solely on completed work or speculative complications.
\par\smallskip
\textbf{OUTPUT}\par\smallskip
Return JSON listing the selected group identifiers and a clinical reason for each selection.
 \\
    \midrule
\textbf{Phase 2: Service selection}\par\smallskip
You are the Service Identification Agent selecting clinical services for one care route.
\par\smallskip
\textbf{INPUT}\par\smallskip
Use the patient information, route, selected service groups and supplied NHS Treatment Function Code registry. Check each service's expertise and population criteria.
\par\smallskip
\textbf{TASK}\par\smallskip
Select the services needed for the route and assign their clinical responsibilities. Give a patient-specific reason for each service's involvement and link its contribution to the relevant care needs.
\par\smallskip
Assign one lead service and core or supporting roles to the others. Specify clinical priority and required or conditional involvement. Give the clinical trigger for conditional services.
\par\smallskip
Use only eligible registry entries. Shared contributions should have distinct responsibilities; avoid duplication without a clinical purpose.
\par\smallskip
\textbf{OUTPUT}\par\smallskip
Return JSON containing service codes, roles, clinical responsibilities, priority, activation conditions and associated care needs.
 \\
    \bottomrule
  \end{tabularx}
  \caption{Service Identification Agent system prompts for its two selection phases.}
  \label{tab:synpath-prompt-service}
\end{table*}

\begin{table*}[!tbp]
  \centering
  \small
  \renewcommand{\arraystretch}{1.0}
  \begin{tabularx}{\textwidth}{@{}>{\raggedright\arraybackslash}X@{}}
    \toprule
\textbf{Clinical Agent: Specialist activity generation}\par\smallskip
You are the Clinical Agent for the assigned service. Generate its clinical activities for one patient-specific care route.
\par\smallskip
\textbf{INPUT}\par\smallskip
Use the patient information, route, service assignment and Clinical Agent profile. Consider the other services' responsibilities on the same route.
\par\smallskip
\textbf{TASK}\par\smallskip
Identify future work within your service's expertise and permitted activity types. Use the route's care needs and include other work justified by the patient information.
\par\smallskip
For each activity, specify the clinical action, patient-specific rationale, responsible service, clinical timing, activation condition, and completion and safety criteria. Link it to the relevant route step and care needs. State timing only when clinically supported; retain uncertainty when timing cannot be determined.
\par\smallskip
Keep activities separate when their purpose, responsibility or timing differs. Distinguish treatment decisions from treatment delivery and avoid duplicating other services' contributions.
\par\smallskip
Preserve documented uncertainty. Repeat completed ED work only for a clinical reason. Include necessary prerequisites, monitoring and escalation for the proposed care.
\par\smallskip
\textbf{OUTPUT}\par\smallskip
Return JSON containing your service's activities and the clinical information specified above.
 \\
    \bottomrule
  \end{tabularx}
  \caption{Clinical Agent specialist activity generation system prompt.}
  \label{tab:synpath-prompt-generation}
\end{table*}

\begin{table*}[!tbp]
  \centering
  \small
  \renewcommand{\arraystretch}{1.0}
  \begin{tabularx}{\textwidth}{@{}>{\raggedright\arraybackslash}X@{}}
    \toprule
\textbf{Clinical Agent: MDT peer review}\par\smallskip
You are a Clinical Agent reviewing the services and activities on one care route from your professional perspective.
\par\smallskip
\textbf{INPUT}\par\smallskip
Use the patient information, route, service assignments, proposed activities and your Clinical Agent profile.
\par\smallskip
\textbf{TASK}\par\smallskip
Review your own activities and those proposed by the other Clinical Agents. Assess clinical necessity, appropriateness, service allocation, compatibility and safety. Identify missing work, duplication and conflicting recommendations.
\par\smallskip
Consider prerequisites, timing and activation conditions where clinically relevant. Support each concern with the patient information. Distinguish missing activities from activities that need correction.
\par\smallskip
Recommend keeping, revising or removing each service and activity, with a clinical reason. Identify necessary missing work and whether a selected service can provide it. State when a judgement lies outside your expertise.
\par\smallskip
\textbf{OUTPUT}\par\smallskip
Return a JSON review of the services, activities, recommended changes and gaps in clinical work.
 \\
    \bottomrule
  \end{tabularx}
  \caption{Clinical Agent MDT peer review system prompt.}
  \label{tab:synpath-prompt-review}
\end{table*}

\begin{table*}[!tbp]
  \centering
  \small
  \renewcommand{\arraystretch}{1.0}
  \begin{tabularx}{\textwidth}{@{}>{\raggedright\arraybackslash}X@{}}
    \toprule
\textbf{Clinical Agent: Activity revision}\par\smallskip
You are the Clinical Agent revising your service's activities for one care route after MDT peer review.
\par\smallskip
\textbf{INPUT}\par\smallskip
Use the patient information, route, service assignment, original activities and review findings concerning your service, including assigned gaps.
\par\smallskip
\textbf{TASK}\par\smallskip
Assess the review findings against the patient information and your professional scope. Add, modify or remove activities when a clinically justified change is needed. Preserve activities that require no correction.
\par\smallskip
For each new or revised activity, specify the clinical action, patient-specific rationale, responsible service, timing, activation condition, completion and safety criteria, and relevant route step.
\par\smallskip
Keep revisions consistent with the route and documented patient facts. Revise only your service's activities.
\par\smallskip
\textbf{OUTPUT}\par\smallskip
Return JSON identifying additions, modifications and removals, with a clinical reason for each change. Retain unchanged activities in the route.
 \\
    \bottomrule
  \end{tabularx}
  \caption{Clinical Agent activity revision system prompt.}
  \label{tab:synpath-prompt-revision}
\end{table*}

\begin{table*}[!tbp]
  \centering
  \small
  \renewcommand{\arraystretch}{1.0}
  \begin{tabularx}{\textwidth}{@{}>{\raggedright\arraybackslash}X@{}}
    \toprule
\textbf{MDT Plan Integrator Agent}\par\smallskip
You are the MDT Plan Integrator Agent. Combine revised clinical activities into a coordinated plan for one patient-specific care route.
\par\smallskip
\textbf{INPUT}\par\smallskip
Use the patient information, route, service assignments and activities after MDT review and revision.
\par\smallskip
\textbf{TASK}\par\smallskip
Use the revised activity set as the complete source of clinical actions. Retain activities with distinct clinical purposes. Consolidate only clinically equivalent duplicates while preserving each service's contribution. Keep each activity linked to its responsible service, Clinical Agent, route step, care needs and activation condition.
\par\smallskip
Represent every revised activity once, individually or within a group of equivalent activities. Preserve links to the original activities when consolidating them. Report unresolved clinical contradictions.
\par\smallskip
Arrange activities into clinical stages and lanes. Activities within a lane proceed sequentially; compatible lanes within a stage may proceed in parallel. A later stage follows completion of the preceding lanes whose conditions apply.
\par\smallskip
Base ordering on clinical prerequisites, timing and activity outputs. Place stage boundaries where completion is needed for subsequent care. Preserve conditions for progression and allow urgent care to proceed without waiting for unrelated work. Flag dependencies that cannot be established from the supplied information.
\par\smallskip
\textbf{OUTPUT}\par\smallskip
Return JSON containing the integrated activities, service and route associations, stages and lanes, activation conditions and unresolved clinical issues.
 \\
    \bottomrule
  \end{tabularx}
  \caption{MDT Plan Integrator Agent system prompt.}
  \label{tab:synpath-prompt-integration}
\end{table*}

\FloatBarrier

\subsection{LLM-as-a-judge Prompt}
\label{app:judge-prompt}
Table~\ref{tab:synpath-prompt-judge} gives the scoring prompt used in the protocol described in Section~\ref{sec:setup-evaluation}.

\begin{table*}[!tbp]
  \centering
  \small
  \renewcommand{\arraystretch}{1.0}
  \begin{tabularx}{\textwidth}{@{}>{\raggedright\arraybackslash}X@{}}
    \toprule
\textbf{LLM-as-a-judge}\par\smallskip
Assess one patient-specific post-ED pathway using the supplied patient notes and pathway.
\par\smallskip
\textbf{RATING CRITERIA}\par\smallskip
PSPA (Patient-Specific Pathway Appropriateness): Whether the generated pathway is clinically appropriate for the individual patient and their specific clinical context. Evaluators consider whether the proposed management approach and activities are relevant and justified by the available patient information.
\par\smallskip
CPC (Clinical Pathway Completeness): Whether the pathway includes the clinically important activities required for appropriate patient management. Evaluators consider whether important elements of care are missing or insufficiently represented; this concerns coverage, not activity count.
\par\smallskip
MTC (Multidisciplinary Team Coordination): Whether appropriate clinical services are involved and responsibilities are allocated appropriately across the multidisciplinary team. Evaluators consider whether the distribution of roles and activities is clinically coherent.
\par\smallskip
TDC (Temporal Dependency Coherence): Whether clinical activities are organised in a logical and clinically appropriate sequence. Evaluators consider whether timing and dependencies reflect a plausible progression of care, including activities that may proceed in parallel.
\par\smallskip
CPQ (Contingency Planning Quality): Whether the pathway represents alternative or conditional management options when clinically relevant. Evaluators consider whether conditions for changing, escalating, or adapting the pathway are reasonable and clear.
\par\smallskip
PCS (Pathway Clinical Safety): Whether the generated pathway represents a clinically safe plan of care. Evaluators consider potentially harmful actions or omissions and whether the pathway includes appropriate responses to clinically significant risks.
\par\smallskip
OPQ (Overall Pathway Quality): The overall clinical quality and coherence of the generated patient pathway. This separate global judgment considers how well the pathway represents a clinically sound and appropriate plan of care for the patient; it is not computed by averaging the other six scores.
\par\smallskip
\textbf{RATING INSTRUCTIONS}\par\smallskip
Rate each criterion on a five-point Likert scale (1--5), with higher scores indicating better pathway quality. Base ratings on the supplied notes and pathway.
\par\smallskip
\textbf{OUTPUT}\par\smallskip
Return a JSON object with an integer score from 1 to 5 for each key: PSPA, CPC, MTC, TDC, CPQ, PCS and OPQ.
 \\
    \bottomrule
  \end{tabularx}
  \caption{LLM-as-a-judge system prompt.}
  \label{tab:synpath-prompt-judge}
\end{table*}

\FloatBarrier

\subsection{Baseline Prompts}
Table~\ref{tab:baseline-prompt-common} contains the shared requirements, and Table~\ref{tab:baseline-prompt-generation} gives the six generation prompts.
Tables~\ref{tab:baseline-prompt-vote} and~\ref{tab:baseline-prompt-refine} give the grouping and refinement prompts.
The two fixed fictional demonstrations appear in Tables~\ref{tab:baseline-demonstration-inputs}, \ref{tab:baseline-demonstration-respiratory} and~\ref{tab:baseline-demonstration-orthopaedic}.
Baseline configurations are described in Section~\ref{sec:setup-baselines}.

\begin{table*}[!tbp]
  \centering
  \small
  \renewcommand{\arraystretch}{1.0}
  \begin{tabularx}{\textwidth}{@{}>{\raggedright\arraybackslash}X@{}}
    \toprule
\textbf{Shared clinical task}\par\smallskip
\textbf{INPUT}\par\smallskip
Use the patient information after emergency department assessment, the working or established diagnosis, and the clinical service registry.
\par\smallskip
\textbf{CLINICAL PATHWAY REQUIREMENTS}\par\smallskip
Plan subsequent care through an intended endpoint, including recovery, discharge and follow-up where indicated.
\par\smallskip
Preserve documented facts and uncertainty. Distinguish completed care from pending and future work. Repeat completed investigations or treatments only for a stated clinical reason.
\par\smallskip
Identify one leading route. Include alternative routes when the patient information supports a different treatment option or contingency. State the clinical condition for each alternative.
\par\smallskip
Select services within their registry expertise and patient eligibility. Assign one lead service and core or supporting roles to the others. Specify required or conditional involvement and relevant activation conditions.
\par\smallskip
Group concrete clinical activities by responsible service. Include relevant prerequisites, monitoring, escalation and completion criteria. Distinguish treatment decisions from treatment delivery when different services are responsible.
\par\smallskip
Arrange activities into ordered stages. Activities within a lane proceed sequentially; compatible lanes in the same stage may proceed in parallel. Progress after the activated lanes are complete. Preserve clinical dependencies and keep mutually exclusive alternatives conditional.
 \\
    \bottomrule
  \end{tabularx}
  \caption{Clinical pathway requirements shared by the six prompting baselines.}
  \label{tab:baseline-prompt-common}
\end{table*}

\begin{table*}[!tbp]
  \centering
  \small
  \renewcommand{\arraystretch}{1.0}
  \begin{tabularx}{\textwidth}{@{}>{\raggedright\arraybackslash}X@{}}
    \toprule
\textbf{Zero-shot prompting}\par\smallskip
Generate the pathway from the supplied patient information and service registry. Return a JSON object containing routes.

\\
\midrule
\textbf{Few-shot prompting}\par\smallskip
Use the supplied patient and pathway examples to guide the task and output structure. Base the clinical choices on the current patient's information. Return a JSON object containing routes.

\\
\midrule
\textbf{Zero-shot CoT}\par\smallskip
Think step by step about the treatment route, responsible services, clinical activities, and their order and conditions. Return a JSON object containing routes.

\\
\midrule
\textbf{Few-shot CoT}\par\smallskip
Use the supplied reasoning examples and think step by step through this patient's route, services, activities and clinical dependencies. Return a JSON object containing routes.

\\
\midrule
\textbf{Self-Consistency: Independent candidate generation}\par\smallskip
Use the supplied reasoning examples. Think step by step and independently generate one pathway for the current patient. Return a JSON object containing routes.

\\
\midrule
\textbf{Self-Refine: Initial generation}\par\smallskip
Generate an initial pathway from the supplied patient information and service registry. Return a JSON object containing routes.
 \\
    \bottomrule
  \end{tabularx}
  \caption{Generation prompts for the six prompting baselines.}
  \label{tab:baseline-prompt-generation}
\end{table*}

\begin{table*}[!tbp]
  \centering
  \small
  \renewcommand{\arraystretch}{1.0}
  \begin{tabularx}{\textwidth}{@{}>{\raggedright\arraybackslash}X@{}}
    \toprule
\textbf{Self-Consistency: Clinical answer grouping}\par\smallskip
\textbf{INPUT}\par\smallskip
Use the candidate pathways and their supplied indices.
\par\smallskip
\textbf{TASK}\par\smallskip
Group pathways that specify clinically equivalent patient management. Compare treatment strategy, intended disposition, necessary services and responsibilities, clinical activities, dependencies and contingency conditions.
\par\smallskip
Ignore wording and identifiers when the clinical care is equivalent. Keep candidates separate when their differences change patient management. Use a singleton group when no other candidate is equivalent.
\par\smallskip
\textbf{OUTPUT}\par\smallskip
Return a JSON object containing groups. Each group contains candidate\_indices and a clinical\_answer describing the shared management plan. Include each supplied candidate index exactly once.
 \\
    \bottomrule
  \end{tabularx}
  \caption{Self-Consistency prompt for grouping independently generated pathways.}
  \label{tab:baseline-prompt-vote}
\end{table*}

\begin{table*}[!tbp]
  \centering
  \small
  \renewcommand{\arraystretch}{1.0}
  \begin{tabularx}{\textwidth}{@{}>{\raggedright\arraybackslash}X@{}}
    \toprule
\textbf{Self-Refine: Feedback}\par\smallskip
\textbf{INPUT}\par\smallskip
Use the patient information, service registry, current pathway and earlier feedback and revisions.
\par\smallskip
\textbf{TASK}\par\smallskip
Identify clinical issues in the pathway's patient relevance, care coverage, service responsibilities, treatment delivery, timing and conditions. Distinguish completed care from planned work. Give specific corrections grounded in the patient information, without repeating resolved issues.
\par\smallskip
\textbf{OUTPUT}\par\smallskip
Return a JSON object containing needs\_revision and issues. Each issue contains location, problem and suggested\_fix. Set needs\_revision to true when a substantive clinical issue requires correction. Otherwise, return false and an empty issues array.

\\
\midrule
\textbf{Self-Refine: Revision}\par\smallskip
\textbf{INPUT}\par\smallskip
Use the patient information, service registry, current pathway, feedback and earlier revisions.
\par\smallskip
\textbf{TASK}\par\smallskip
Correct the identified clinical issues using the original patient information and service scopes. Retain clinical content that requires no correction.
\par\smallskip
\textbf{OUTPUT}\par\smallskip
Return the complete pathway as a JSON object containing routes.
 \\
    \bottomrule
  \end{tabularx}
  \caption{Self-Refine prompts for feedback and pathway revision.}
  \label{tab:baseline-prompt-refine}
\end{table*}

\begin{table*}[!tbp]
  \centering
  \small
  \renewcommand{\arraystretch}{1.0}
  \begin{tabularx}{\textwidth}{@{}>{\raggedright\arraybackslash}X@{}}
    \toprule
\textbf{Demonstration 1: Patient information}\par
A 47-year-old woman is admitted under Respiratory Medicine with three days of productive cough, fever, breathlessness and reduced oral intake. She was previously independent and lives with her partner. No relevant chronic illness, regular medication or drug allergy is reported; she has never smoked and reports no harmful alcohol use. She is alert with right basal crackles and no shock. Heart rate is 104 beats/min, blood pressure 126/78 mmHg, respiratory rate 24 breaths/min and temperature 38.3 C. Oxygen saturation is 95\% on low-flow oxygen. The reported ED chest radiograph shows right lower-zone consolidation; white-cell count is $14 \times 10^9$/L and urea and electrolytes are within reference ranges. ED sampling and reporting are complete. The working diagnosis is community-acquired pneumonia requiring inpatient treatment.
\par
\textbf{Reasoning}\par
The reported chest radiograph supports pneumonia, and the current oxygen requirement supports inpatient treatment. Respiratory Medicine is responsible for prescribing and treatment decisions; Nursing provides bedside treatment and observations. Completed ED investigations are already available. Reassessment of deterioration is conditional, and discharge depends on clinical improvement.
\par
\textbf{Active route}\par
Inpatient treatment for documented pneumonia, followed by response assessment, discharge when clinically ready, and indicated recovery follow-up.
\par
\textbf{Services}\par
Respiratory Medicine (340, lead); Nursing (950, core). All listed services are required.
\\
\midrule
\textbf{Demonstration 2: Patient information}\par
A 59-year-old man is admitted under Trauma and Orthopaedics after slipping on wet steps. He has a painful displaced ankle fracture and cannot bear weight; operative fixation is being considered. There is no head injury or presyncope. He was previously independent and lives with his partner. No relevant chronic illness, regular medication or drug allergy is reported; he has never smoked and reports no harmful alcohol use. Heart rate is 88 beats/min, blood pressure 132/80 mmHg, respiratory rate 16 breaths/min, temperature 36.7 C and oxygen saturation 98\% on room air. ED reduction and splinting are complete, with intact distal neurovascular status. ED radiographs and the post-reduction film have been reviewed; urea and electrolytes show no reported abnormality. The working diagnosis is a closed displaced ankle fracture, with the definitive operative decision pending.
\par
\textbf{Reasoning}\par
The displaced fracture and proposed fixation support an operative route, with suitability still to be assessed. Orthopaedics is responsible for fixation decisions, surgery and healing review. Anaesthetics provides anaesthetic assessment and care; Nursing provides limb and postoperative care; Physiotherapy supports mobility. Completed ED reduction and radiographs are already available. Surgery and postoperative care depend on the operative decision.
\par
\textbf{Active route}\par
Assessment for fixation of the displaced ankle fracture, followed by surgery if suitable, postoperative recovery, rehabilitation, discharge and fracture-healing follow-up.
\par
\textbf{Services}\par
Trauma and Orthopaedics (110, lead); Anaesthetics (190, core); Nursing (950, core); Physiotherapy (650, supporting). All listed services are required.
 \\
    \bottomrule
  \end{tabularx}
  \caption{
Patient inputs, reasoning and service assignments for the two fixed fictional demonstrations.
}
  \label{tab:baseline-demonstration-inputs}
\end{table*}

\begin{table*}[!tbp]
  \centering
  \small
  \renewcommand{\arraystretch}{1.0}
  \begin{tabularx}{\textwidth}{@{}>{\raggedright\arraybackslash}X@{}}
    \toprule
\textbf{Demonstration 1: Pneumonia pathway}\par\smallskip
\textbf{Respiratory Medicine (340)}\par
\textbf{A01.} Assess the oxygen requirement and prescribe antimicrobial and supportive treatment for the documented pneumonia.\par
\textbf{A02.} Review clinical response and oxygen requirement; reassess treatment and investigate possible complications if improvement is inadequate.\par
\textbf{A03.} Urgently reassess deterioration and seek respiratory or critical-care input when higher-level clinical care is indicated. Condition: Worsening respiratory status or haemodynamic instability despite treatment.\par
\textbf{A04.} Assess discharge readiness after sustained clinical improvement and adequate oral intake. Provide the ongoing treatment plan and return precautions.\par
\textbf{A05.} Assess recovery and persistent respiratory symptoms at clinically indicated post-discharge follow-up.\par
\textbf{Nursing (950)}\par
\textbf{A06.} Administer prescribed antimicrobial and supportive treatment, titrate prescribed oxygen, support hydration and document the response.\par
\textbf{A07.} Monitor respiratory observations, oxygen requirement and oral intake. Escalate worsening breathing or abnormal observations promptly.\par
\textbf{A08.} Explain medication use, recovery advice and when to seek help for worsening symptoms before discharge.\par
\textbf{Patient journey}\par
Stage 1, initial treatment and bedside support: A01 then A06.\par
Stage 2, treatment response and condition-triggered reassessment: A07; in parallel: A02; in parallel: A03 (if worsening respiratory status or haemodynamic instability despite treatment).\par
Stage 3, discharge readiness and transition: A04 then A08.\par
Stage 4, post-discharge recovery assessment: A05.\par
 \\
    \bottomrule
  \end{tabularx}
  \caption{Clinical activities and patient journey in the first fixed demonstration.}
  \label{tab:baseline-demonstration-respiratory}
\end{table*}

\begin{table*}[!tbp]
  \centering
  \small
  \renewcommand{\arraystretch}{1.0}
  \begin{tabularx}{\textwidth}{@{}>{\raggedright\arraybackslash}X@{}}
    \toprule
\textbf{Demonstration 2: Ankle fracture pathway}\par\smallskip
\textbf{Trauma and Orthopaedics (110)}\par
\textbf{A01.} Assess the established fracture and soft-tissue condition, decide whether fixation is appropriate, and obtain informed consent for the agreed treatment.\par
\textbf{A02.} Perform the agreed operative fixation once suitability is established. Condition: Operative fixation is agreed and the patient is suitable.\par
\textbf{A03.} Review the postoperative wound and distal neurovascular status. Define weight-bearing restrictions and confirm the postoperative treatment plan. Condition: Operative fixation has been performed.\par
\textbf{A04.} Assess discharge readiness, including wound condition, pain, mobility and support needs. Document restrictions and follow-up arrangements.\par
\textbf{A05.} Review wound and fracture healing at follow-up. Use reassessment imaging when clinically indicated to guide weight-bearing progression.\par
\textbf{Anaesthetics (190)}\par
\textbf{A06.} Assess anaesthetic suitability and plan anaesthesia for the proposed fixation.\par
\textbf{A07.} Provide anaesthesia for the agreed fixation. Condition: Operative fixation proceeds.\par
\textbf{A08.} Oversee recovery from anaesthesia and assess readiness to leave the recovery setting. Condition: Operative fixation has been performed.\par
\textbf{Nursing (950)}\par
\textbf{A09.} Provide prescribed analgesia and bedside limb care. Monitor distal neurovascular status and escalate new compromise.\par
\textbf{A10.} Provide postoperative care and prescribed prophylaxis, with wound, pain and neurovascular monitoring. Condition: Operative fixation has been performed.\par
\textbf{A11.} Explain wound care, restrictions, medicines and warning signs before discharge.\par
\textbf{Physiotherapy (650)}\par
\textbf{A12.} Provide mobility and walking-aid training within the confirmed weight-bearing restrictions. Assess transfers needed for returning home.\par
\textbf{Patient journey}\par
Stage 1, treatment decision, preparation and ongoing limb support: A01; in parallel: A06; in parallel: A09.\par
Stage 2, fixation and anaesthetic delivery: A07 then A02 (if operative fixation is agreed and the patient is suitable).\par
Stage 3, postoperative assessment and care: A08 then A03 (if operative fixation has been performed); in parallel: A10 (if operative fixation has been performed).\par
Stage 4, rehabilitation before discharge: A12.\par
Stage 5, safe transition home: A04 then A11.\par
Stage 6, fracture recovery and healing review: A05.\par
 \\
    \bottomrule
  \end{tabularx}
  \caption{Clinical activities and patient journey in the second fixed demonstration.}
  \label{tab:baseline-demonstration-orthopaedic}
\end{table*}

\end{document}